\documentclass[letterpaper]{article} 
\usepackage[ccby]{aaai2027} 
\usepackage[hyphens]{url} 
\usepackage{graphicx} 
\usepackage{natbib} 
\usepackage{caption} 
\usepackage{amsmath}
\usepackage{amssymb}
\usepackage{algorithm}
\usepackage{algorithmic}
\usepackage{booktabs}
\usepackage{colortbl}
\usepackage{multirow}
\usepackage{placeins}

\newcommand{\pel}{\textsc{PEL}}
\newcommand{\vesm}{\textsc{VESM}}
\newcommand{\bwb}{\textsc{BWB}}
\newcommand{\rbg}{\textsc{RBG}}
\newcommand{\best}[1]{\textbf{#1}}
\newcommand{\second}[1]{\underline{#1}}
\definecolor{rowgray}{gray}{0.93}
\definecolor{groupgray}{gray}{0.97}

\title{REVIVE: REVisable Inference-time Visual Event Memory for Streaming Video Understanding}
\author{Dezhen Wang, Yu Wang\corresponding}
\affiliations{
    School of Computer Science and Technology, Tongji University, Shanghai 201804, China\\
    dezhenwang0703@163.com, yuwangtj@yeah.net
}

\begin{document}

\maketitle

\begin{abstract}
Streaming video understanding requires models to answer queries at arbitrary times from an ever-growing observed prefix under bounded memory and unknown future queries. Existing training-free controllers limit memory growth by evicting, merging, or summarizing visual tokens, but these irreversible operations prevent later evidence from correcting early event boundaries and linkages. The problem is acute near emerging boundaries, where transient changes, recurring objects, and delayed cues make early assignments uncertain. We call this \emph{Premature Memory Commitment} (PMC). To address this problem, we propose REVIVE, a training-free controller that represents the history of a frozen MLLM as a versioned, revisable event belief state. A Provisional Event Ledger retains recent evidence for direct querying, while Versioned Event Subspace Memory compresses older evidence into event-local subspaces supporting bounded move, split, merge, and reopen operations. Source-linked boundary witnesses retain traceability, and revision-risk allocation directs fixed token and rank budgets toward unstable events. Across Qwen2.5-VL-7B, Qwen3-VL-4B, and LLaVA-OneVision-7B, REVIVE achieves the best StreamingBench score and OVO Real-Time/Backward mean for every backbone. At the same 6K-token budget, it outperforms HERMES by 1.16--3.32\% and 1.70--5.08\%, respectively. Capacity-matched ablations show that revision improves OVO Backward Tracing by 2.62 points and reduces residual revision regret from 18 to 7 points. These results highlight REVIVE's potential for robust long-horizon streaming video understanding under fixed memory by preserving both evidence and its organizational revisability.
\end{abstract}

\begin{links}
    \link{Code}{https://github.com/DZW0703/REVIVE}
\end{links}

\section{Introduction}

Streaming video understanding requires a multimodal model to answer at an arbitrary time using only the observed prefix, while neither stream duration nor future questions are known.
OVO-Bench and StreamingBench evaluate this causal setting through real-time perception, backward tracing, forward responding, and long-horizon contextual questions \cite{niu2025ovobench,lin2026streamingbench,lee2025streamgaze,zhao2026omnipro}.
Unlike offline MLLMs that receive a bounded clip \cite{li2024llavaonevision,bai2025qwen25vl,wang2024qwen2vl}, a streaming system cannot retain every projected token indefinitely, yet a recent window may discard evidence whose relevance emerges later.
\begin{figure}[t]
	\centering
	\includegraphics[width=\linewidth]{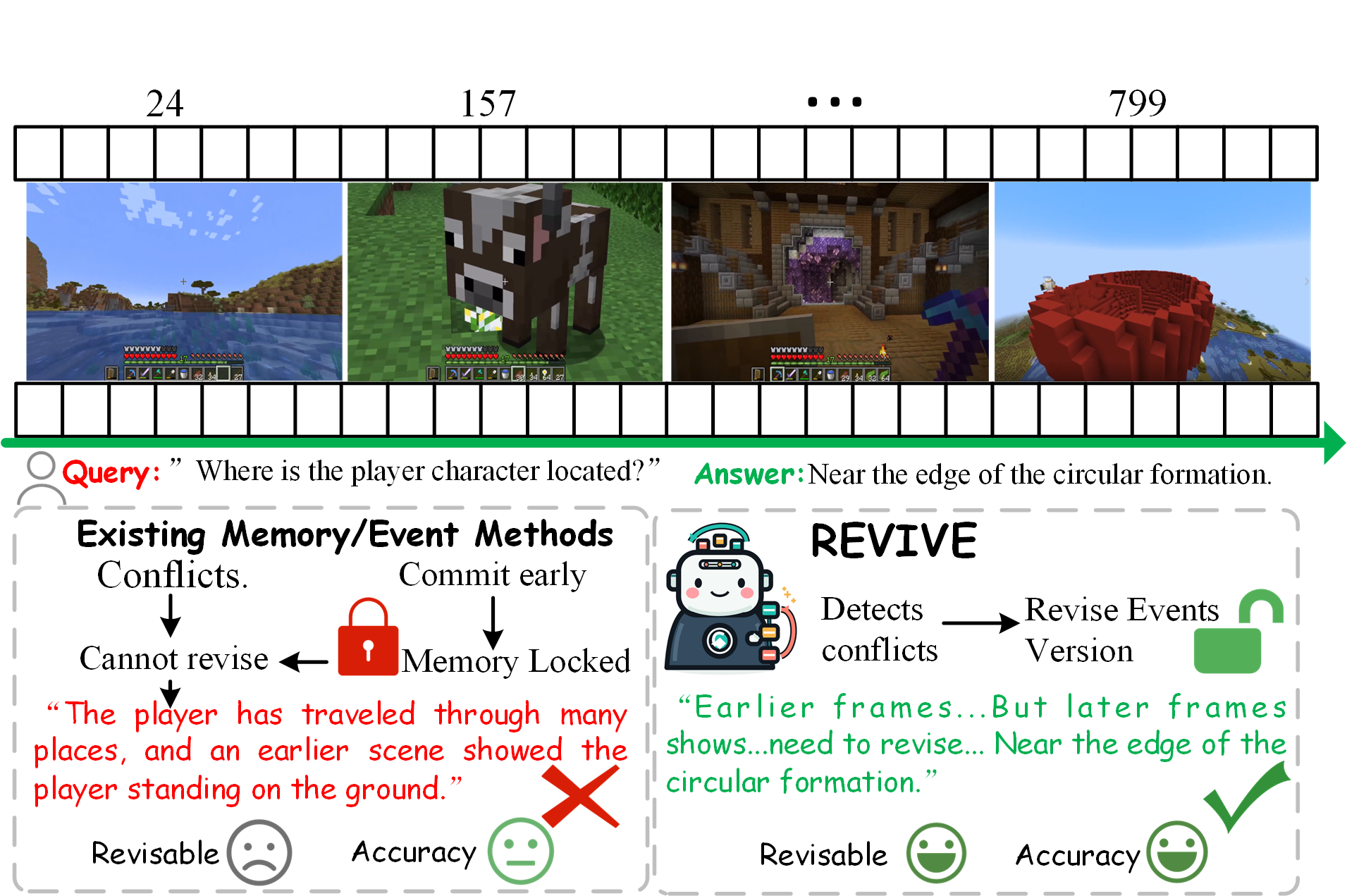}
	\caption{Premature Memory Commitment: later evidence reveals the queried relation, but irreversible memory cannot amend its early interpretation; REVIVE revises event organization under the same budget.}
	\label{fig:small}
\end{figure}

Existing systems either learn recurrent memories, streaming encoders, or response policies \cite{chen2024videollmonline,qian2024videostreaming,zhang2024flashvstream,wang2025videollamb,qian2025dispider,yao2025timechatonline,yang2025livestar,zeng2025streamforest,guan2026vst}, or compress visual tokens and KV caches without training \cite{yang2025visionzip,jin2025streamingassistant,park2026dynatok,song2026causalmem,mahdizadeh2026cords,ge2026selectstream,di2025rekv,ning2026livevlm,yang2025streammem,chen2025streamkv,chen2026streamingtom,kim2025infinipot,zhang2026hermes}.
These approaches extend usable context but usually commit to a merge, eviction, event index, or summary at write time, when emerging boundaries are still ambiguous: cuts may be transient, objects may recur across non-contiguous intervals, and small cues may become discriminative only later. 

We call the resulting irreversible misorganization \emph{Premature Memory Commitment} (PMC). Unlike forgetting, PMC can retain the correct token but assign it to the wrong event or an ambiguous subspace; unlike confabulation from erroneous predicted descriptions \cite{zhang2025confabulation}, it can occur even when the retained visual evidence is correct. A larger budget may delay PMC but cannot make prior organization revisable.

\begin{figure*}[t]
    \centering
    \includegraphics[width=0.95\linewidth]{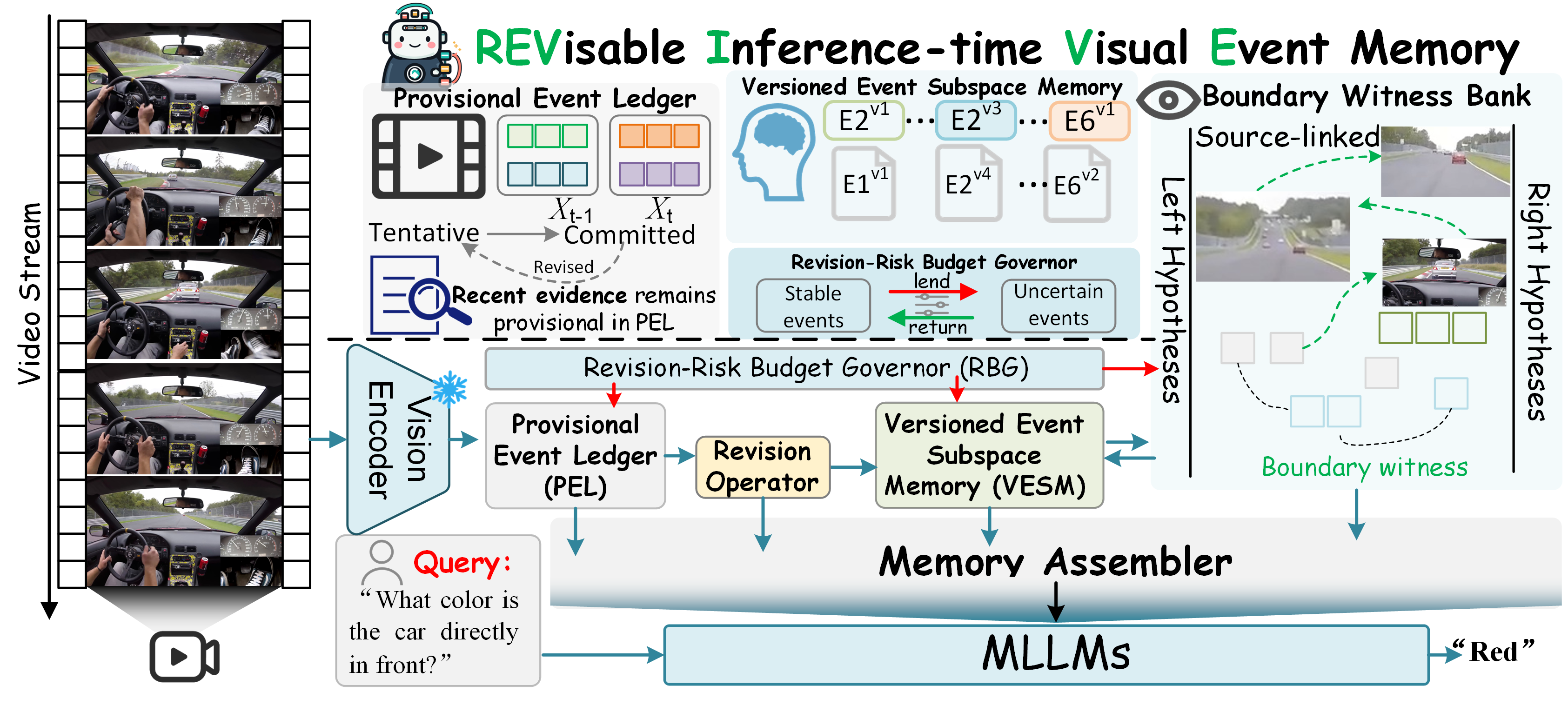}
    \caption{Overview of REVIVE. PEL delays irreversible consolidation, VESM stores versioned event evidence, and BWB preserves boundary tokens. A causal controller performs bounded local revisions, while RBG reallocates fixed token and rank budgets before one-shot frozen-MLLM inference.}
    \label{fig:overview}
\end{figure*}

To address this failure, we propose REVIVE (\textbf{REV}isable \textbf{I}nference-time \textbf{V}isual \textbf{E}vent Memory), shown in Figure~\ref{fig:overview}, which treats memory as a versioned belief state rather than a settled archive.
A Provisional Event Ledger (\pel) keeps recent evidence directly answerable, while Versioned Event Subspace Memory (\vesm) stores older evidence and supports bounded \emph{move}, \emph{split}, \emph{merge}, and \emph{reopen} edits.
A Boundary Witness Bank (\bwb) preserves source-linked evidence near uncertain boundaries, and a Revision-Risk Budget Governor (\rbg) reallocates unchanged token and rank budgets.
The controller operates between a frozen visual projector and frozen MLLM, invokes no language model during memory updates, and preserves one-shot generation.

Our contributions are threefold:
\begin{itemize}
    \item We identify PMC as distinct from forgetting and define Revision Regret to measure the gap recoverable through memory revision.
    \item We introduce a training-free, fixed-budget controller combining provisional evidence, versioned event subspaces, boundary witnesses, local revision, and risk-aware allocation.
    \item We conduct cross-backbone comparisons, controlled interventions, delayed-evidence diagnostics, and audited trace analyses to determine when and why revisability improves streaming video understanding.
\end{itemize}

\section{Related Work}

\subsection{Streaming Models and Bounded Memory}

OVO-Bench and StreamingBench require answers to respect the query timestamp \cite{niu2025ovobench,lin2026streamingbench}.
Learned systems use recurrent memory, continuous dialogue, or response policies \cite{chen2024videollmonline,qian2024videostreaming,zhang2024flashvstream,wang2025videollamb,qian2025dispider,yao2025timechatonline,yang2025livestar,kim2026stride,yang2026dontpause}; ReWind instead learns an instruction-conditioned read--perceive--write memory for long videos \cite{diko2025rewind}.
Training-free methods prune visual tokens \cite{yang2025visionzip,jin2025streamingassistant,park2026dynatok}, maintain bases or coresets \cite{song2026causalmem,mahdizadeh2026cords,ge2026selectstream}, or bound and retrieve KV state \cite{di2025rekv,ning2026livevlm,yang2025streammem,chen2025streamkv,chen2026streamingtom,kim2025infinipot,zhang2026hermes,wang2026streammeco}.
SAVEMem adds semantic guidance and query-adaptive retrieval over a three-tier memory \cite{wu2026savemem}.
These approaches decide what to retain or retrieve; REVIVE keeps the backbone frozen and revisits the event assignment that justified an earlier compression decision.

\subsection{Event-Structured and Revisable Memory}

Event-level organization reduces redundancy while preserving long-range structure.
StreamForest, Vista, Response-G1, and Event-VStream build persistent events, scene-aware retrieval, scene graphs, or transition-triggered updates \cite{zeng2025streamforest,lu2026vista,ma2026responseg1,guo2026eventvstream}; FreshMem, CurveStream, ProtoKV, and FOLIO construct frequency-, curvature-, prototype-, or evidence-aware summaries \cite{li2026freshmem,wang2026curvestream,minh2026protokv,fan2026folio}.
Memory Storyboard transfers temporally segmented short-term observations into long-term memory for streaming self-supervised learning rather than online QA \cite{yang2025memorystoryboard}.
EventMemAgent combines a hierarchical event archive with learned adaptive tool use \cite{wen2026eventmemagent}, whereas OASIS performs uncertainty-triggered retrieval over hierarchical events \cite{liang2026oasis}.
Confabulation-aware modification corrects misinformation in predicted event descriptions \cite{zhang2025confabulation}; REVIVE instead revises the boundary, membership, and non-contiguous linkage of retained visual evidence without another MLLM call or a larger token/rank budget.

\section{Method}

\subsection{Problem Setup and PMC}

A frozen vision encoder and projector map frame \(t\) to
\begin{equation}
	X_t=\{x_{t,j}\}_{j=1}^{n_t},
	\qquad x_{t,j}\in\mathbb{R}^{d}.
\end{equation}
A causal controller observes only \(X_{\leq t}\) and updates
\begin{equation}
	M_t=\Phi(M_{t-1},X_t),
	\qquad |M_t|\leq B,
\end{equation}
where \(B\) is the visible-token budget; it may retain non-visible low-rank statistics within total rank \(K\), but cannot modify model parameters or access future frames.
At query time, the frozen MLLM generates once from \(Q_t\) and timestamp-ordered \(M_t\).

We model each event as a computational hypothesis over timestamped tokens, with \(H_t\) denoting their event assignments; PMC arises when compression irreversibly fixes a locally plausible \(H_\tau\) although later observations support a lower-cost assignment, due to evidence loss, mis-indexing, or an ambiguous low-rank summary.

Let \(A_f\), \(A_m\), and \(A_o^h\) denote fractional accuracy for an irreversible reference, a causal method, and a diagnostic oracle allowed at most \(h\) seconds of later context:
\begin{align}
	\mathrm{RR}_h &= A_o^h-A_f, \\
	\mathrm{ResRR}_h(M) &= A_o^h-A_m, \\
	\mathrm{Close}_h(M) &=
	\frac{A_m-A_f}{A_o^h-A_f+\epsilon}.
\end{align}
Here, regrets are signed percentage-point differences, closure is an unclipped percentage, and \(\epsilon=10^{-8}\); closure is N/A without a positive oracle-recoverable gap.
Component attribution uses capacity-matched no revision, whereas the horizon sweep uses a fixed frozen-commit reference; the oracle receives neither labels nor predictions and does not affect causal accuracy, with complete conventions provided in the Supplementary Material.
\subsection{Overview}

REVIVE maintains a recent provisional ledger and a set of committed event versions:
\begin{equation}
	M_t
	=
	\pel_t
	\cup
	\bigcup_{e \in \mathcal{E}_t}
	\left(P_e^{v_e} \cup W_e^{v_e}\right),
\end{equation}
where \(P_e^{v_e}\) and \(W_e^{v_e}\) denote retained event-core tokens and boundary witnesses, respectively.
Each event version is
\begin{equation}
	E_e^v=\left(I_e^v,U_e^v,P_e^v,W_e^v,c_e^v,\pi_e^v\right),
\end{equation}
where \(I_e^v\) denotes temporal intervals, \(U_e^v\) an orthonormal local basis, \(c_e^v\) confidence, and \(\pi_e^v\) lightweight parent/operation lineage; only \(P_e^v\), \(W_e^v\), and \pel{} tokens are visible to the MLLM, whereas bases and lineage remain controller state.

For each new frame, REVIVE measures how well the active provisional subspace explains its tokens and appends them to \pel, a bounded high-fidelity buffer that remains visible at query time and introduces no look-ahead latency.
When a persistent boundary or the ledger horizon triggers consolidation, the controller evaluates bounded local alternatives, including matches to recent historical events, and creates new versions only for events modified by the accepted alternative.
Finally, \rbg{} reallocates token and rank quotas, after which visible tokens are restored to timestamp order.

Together, these stages form a causal revise-before-compress loop: the provisional ledger preserves boundary ambiguity, local versioning confines corrections to affected events, and risk-aware reallocation maintains a fixed budget, allowing later evidence to amend earlier event assignments without delaying prediction or accessing future frames.
\subsection{Provisional Ledger and Robust Boundary Evidence}

For token \(x\) and event basis \(U_e\), the event-local relative residual is
\begin{equation}
r(x,U_e)=
\frac{\lVert x-U_eU_e^\top x\rVert_2}
{\lVert x\rVert_2+\epsilon}.
\label{eq:residual}
\end{equation}
The current frame novelty is the median token residual,
\begin{equation}
\nu_t=\operatorname{median}_{j}r(x_{t,j},U_e).
\end{equation}
Because residual scales vary across videos, we convert novelty to a robust posterior using the recent active-event history:
\begin{equation}
q_t=\sigma\!\left(
\frac{\nu_t-\operatorname{median}(\mathcal{N}_e)}
{T_q\,[\operatorname{MAD}(\mathcal{N}_e)+\epsilon]}
\right),
\label{eq:boundary}
\end{equation}
where \(\mathcal{N}_e\) is a bounded novelty history and \(\sigma\) is the sigmoid.
A boundary is considered persistent only after \(q_t\) stays above a threshold for \(L\) frames.
The active basis is updated online from high-energy residual directions and capped by its assigned rank.

\pel{} contains the most recent timestamped tokens and their provisional boundary statistics.
Within its fixed quota \(B_{\pel}\), it retains discriminative recent evidence and consolidates the oldest stable segment when its token or temporal horizon is reached.
Because current ledger tokens always remain in \(M_t\), \pel{} delays consolidation without delaying an answer. Frames around a brief novelty spike can therefore remain available to the query without immediately triggering consolidation. The persistence test filters transient changes, while the ledger horizon limits how long the segment stays provisional.
\subsection{Versioned Event Subspaces and Local Revision}
When a provisional segment is consolidated, REVIVE compares only \emph{keep}, \emph{split}, \emph{merge}, \emph{move}, and \emph{reopen} hypotheses.
All candidate subspaces are refit at the same local rank, preventing a larger stored rank from obtaining an artificial objective advantage.
For hypothesis \(H\), let \(S_e(H)\) be the tokens assigned to event \(e\), \(N_H=\sum_e |S_e(H)|\), and \(\widetilde W_{ab}(H)\) the tokens within one frame of the boundary between adjacent events \(a,b\).
The implementation scores
\begin{align}
J(H)={}&
\frac{1}{N_H}\sum_{e\in H}\sum_{x\in S_e(H)}
r(x,U_e(H))^2
+\lambda_E|H| \nonumber\\
&+\lambda_W\sum_{(a,b)\in\mathcal{A}(H)}
\frac{1}{|\widetilde W_{ab}|} \nonumber\\
&\qquad\times\sum_{w\in\widetilde W_{ab}}
e^{-5|r(w,U_a)-r(w,U_b)|},
\label{eq:objective}
\end{align}
where \(\mathcal{A}(H)\) is the set of adjacent pairs.
The first term is a token-weighted global residual; the second discourages gratuitous fragmentation; and the third penalizes boundaries whose nearby evidence is similarly explained by both sides.
The revision advantage is
\begin{equation}
\Delta J=J(H_{\mathrm{current}})
-\min_{H_{\mathrm{alt}}\in\mathcal{H}_{\mathrm{local}}}J(H_{\mathrm{alt}}).
\label{eq:deltaj}
\end{equation}
A revision is accepted only if \(\Delta J>\tau_{\mathrm{rev}}\); the global budgets are then enforced by deterministic pruning.

Split, merge, and move revise local boundary topology; reopen reconnects a non-contiguous historical event; and keep creates a new event when no edit clears the margin.
Accepted edits create new versions with parent and operation lineage, leaving all unaffected versions unchanged.
\begin{table*}[t]
	\centering
	\begingroup
	\small
	\setlength{\tabcolsep}{5.2pt}
	\begin{tabular}{@{}llcccc@{}}
		\toprule
		\multirow{2}{*}{\textbf{Method}} & \multirow{2}{*}{\textbf{Backbone / budget}} & \multicolumn{1}{c}{\textbf{StreamingBench}} & \multicolumn{3}{c}{\textbf{OVO-Bench}} \\
		\cmidrule(lr){3-3}\cmidrule(l){4-6}
		& & \textbf{Real-Time} $\uparrow$ & \textbf{Real-Time} $\uparrow$ & \textbf{Backward} $\uparrow$ & \textbf{RT/BW Mean} $\uparrow$ \\
		\midrule
		\rowcolor{groupgray}\multicolumn{6}{c}{\textbf{Open-source online MLLMs}} \\
		Flash-VStream \cite{zhang2024flashvstream} & trained 7B, 1 fps & 23.23 & 29.86 & 25.35 & 27.61 \\
		VideoLLM-Online \cite{chen2024videollmonline} & trained 8B, 2 fps & 35.99 & 20.79 & 17.73 & 19.26 \\
		Dispider \cite{qian2025dispider} & trained 7B, 1 fps & 67.63 & 54.55 & 36.06 & 45.31 \\
		TimeChat-Online \cite{yao2025timechatonline} & trained 7B, 1 fps & \second{75.36} & \best{61.90} & \second{41.70} & \second{51.80} \\
		StreamForest \cite{zeng2025streamforest} & trained 7B, 1 fps & \best{77.26} & \second{61.20} & \best{52.02} & \best{56.61} \\
		\midrule
		\rowcolor{groupgray}\multicolumn{6}{c}{\textbf{Training-free methods on Qwen2.5-VL-7B}} \\
		Qwen2.5-VL & 1 fps & 73.31 & 59.90 & 44.65 & 52.28 \\
		\rowcolor{rowgray}$+$ HERMES \cite{zhang2026hermes} & 6K tokens, 1 fps & 78.72 & 68.42 & 48.10 & 58.26 \\
		\rowcolor{rowgray}$+$ HERMES \cite{zhang2026hermes} & 4K tokens, 1 fps & \second{79.44} & \second{68.98} & \second{49.43} & \second{59.21} \\
		\rowcolor{rowgray}$+$ \textbf{REVIVE (ours)} & 6K tokens, 1 fps & \best{80.46} & \best{69.61} & \best{52.82} & \best{61.22} \\
		\midrule
		\rowcolor{groupgray}\multicolumn{6}{c}{\textbf{Training-free methods on Qwen3-VL-4B}} \\
		Qwen3-VL-4B & 2 fps & 78.32 & 70.67 & 50.05 & 60.36 \\
		\rowcolor{rowgray}$+$ HERMES \cite{zhang2026hermes} & 6K tokens, 2 fps & \second{78.40} & 71.90 & 54.00 & 62.95 \\
		\rowcolor{rowgray}$+$ HERMES \cite{zhang2026hermes} & 4K tokens, 2 fps & 78.24 & \second{72.32} & \best{55.03} & \second{63.68} \\
		\rowcolor{rowgray}$+$ \textbf{REVIVE (ours)} & 6K tokens, 2 fps & \best{79.31} & \best{73.09} & \second{54.95} & \best{64.02} \\
		\midrule
		\rowcolor{groupgray}\multicolumn{6}{c}{\textbf{Other reported training-free protocols}} \\
		CausalMem \cite{song2026causalmem} & LLaVA-OV, 12K & \best{74.30} & \second{65.70} & -- & -- \\
		FreshMem \cite{li2026freshmem} & Qwen2-VL, reported & \second{74.20} & \best{66.67} & \best{54.04} & \best{60.36} \\
		CoRDS \cite{mahdizadeh2026cords} & Qwen2-VL, 6K & 73.43 & 61.55 & \second{50.46} & \second{56.01} \\
		\midrule
		\rowcolor{groupgray}\multicolumn{6}{c}{\textbf{Training-free streaming memory on LLaVA-OneVision-7B}} \\
		LLaVA-OneVision & 64 frames & 71.34 & 63.06 & 43.64 & 53.35 \\
		$+$ ReKV \cite{di2025rekv} & 0.5 fps & 69.22 & 57.33 & 44.16 & 50.75 \\
		$+$ LiveVLM \cite{ning2026livevlm} & 0.5 fps & 72.92 & -- & -- & -- \\
		$+$ StreamKV \cite{chen2025streamkv} & 0.5 fps & 68.80 & -- & -- & -- \\
		\rowcolor{rowgray}$+$ HERMES \cite{zhang2026hermes} & 6K tokens, 0.5 fps & 72.63 & 65.07 & 48.80 & 56.94 \\
		\rowcolor{rowgray}$+$ HERMES \cite{zhang2026hermes} & 4K tokens, 0.5 fps & \second{73.23} & \best{66.34} & \second{50.20} & \second{58.27} \\
		\rowcolor{rowgray}$+$ \textbf{REVIVE (ours)} & 6K tokens, 0.5 fps & \best{75.04} & \second{66.27} & \best{51.34} & \best{58.81} \\
		\bottomrule
	\end{tabular}
	\endgroup
	\caption{StreamingBench and OVO-Bench results under reported backbone, budget, and sampling protocols. RT/BW Mean is the arithmetic mean of the two OVO tracks. Published baseline values are transcribed from the cited papers; REVIVE rows are our runs. Bold and underline denote the best and second-best values within each displayed group. Groups with different backbones or protocols are not directly ranked.}
	\label{tab:published}
\end{table*}
\subsection{Boundary Witnesses and Revision-Risk Budgets}

A high-residual token is not necessarily useful for deciding between two adjacent events.
\bwb{} instead selects original tokens that are both close to the candidate boundary \(\hat{\tau}\) and differentially explained by the neighboring subspaces:
\begin{equation}
\omega(x;a,b)=
\exp\!\left(-\frac{|t_x-\hat{\tau}|}{\sigma_\tau}\right)
\left|r(x,U_a)-r(x,U_b)\right|.
\label{eq:witness}
\end{equation}
Selected tokens retain their original frame identifiers and current event assignment and receive a separate quota within each event.
Random witnesses with the same cardinality form a capacity-matched negative control.

Stable and unstable events should not receive identical resources.
For event \(e\), \rbg{} computes
\begin{equation}
\rho_e=
\mathcal{H}(q_e^{s})+\mathcal{H}(q_e^{e})
+\lambda_r\bar r_e
+\lambda_v\min\!\left(\frac{n_e^{\mathrm{rev}}}{V_{\max}},1\right),
\label{eq:risk}
\end{equation}
where \(\mathcal{H}\) is binary entropy, \(q_e^s,q_e^e\) are the event's start/end boundary posteriors, \(\bar r_e\) is mean residual, and \(n_e^{\mathrm{rev}}\) is revision count.
After minimum allocations, remaining token and rank budgets are distributed by \(\operatorname{softmax}(\rho_e/T)\).
The controller enforces
\begin{equation}
\sum_e b_e+B_{\pel}\leq B,\qquad
\sum_e k_e+K_{\pel}\leq K.
\label{eq:budgets}
\end{equation}
Each event then prunes its visible core and refits its basis to the assigned rank; exact basis maintenance, scoring rules, operation constraints, and update pseudocode are provided in the Supplementary Material.

\subsection{Causality, Complexity, and Training-Free Operation}
REVIVE never accesses frames later than the current timestamp during official evaluation.
Reopening an event changes an internal partition of already observed evidence; it does not expose future video.
The controller has no trainable parameters or backward pass, modifies only projected visual-token state, and invokes no MLLM during updates.
REVIVE caps online state at 64 event versions, eight intervals per event, 256 in-memory audit entries, and 12 local hypotheses per consolidation.
For token dimension \(d\) and new-frame token count \(n_t\), its online storage and worst-case per-frame controller work are
\begin{align}
	\mathcal{S}_{\mathrm{mem}}
	&=\mathcal{O}\!\left((B+K)d+(R_{\max}+1)E_{\max}I_{\max}\right),\\
	\mathcal{C}_{\mathrm{ctrl}}
	&=\mathcal{O}\!\left(n_t dK+H_{\max}BdK+E_{\max}\right).
\end{align}
respectively. At the event cap, the lowest-risk committed event is coalesced with its nearest temporal neighbor; excess intervals are merged by temporal proximity, stale timestamp entries are removed, and the state is re-pruned under \(B\) and \(K\). Older audit records are streamed to disk rather than counted as online state. Both bounds are therefore independent of stream length for fixed caps; full accounting is provided in the Supplementary Material.

\section{Experiments}
\subsection{Experimental Setup}
\paragraph{Benchmarks.}
We evaluate OVO-Bench \cite{niu2025ovobench}, which reports RT, BW, FW, and their macro-average, and the complete official 2,500-question StreamingBench test set \cite{lin2026streamingbench}, reporting question-level Stream-RT accuracy.
BW is the principal PMC stress test because evidence may become relevant only after a delay.
For mechanism diagnostics, we identify questions with a manually verifiable delay between an ambiguous event assignment and its corrective frame, sample without replacement 20 questions from each of five delay bins using seed 42, and freeze all 100 IDs and annotated intervals independently of model outcomes.
Annotators are blinded to answers, predictions, and method identities.
The diagnostic oracle receives the same question and observed prefix as the causal methods, may inspect at most \(h\) seconds after the designated commitment point but never beyond the query timestamp, and receives neither answer labels nor model predictions; we use \(h=4\) s unless varied in Figure~\ref{fig:statistics}.

\begin{table*}[t]
	\centering
	\begingroup
	\small
	\setlength{\tabcolsep}{5.1pt}
	\begin{tabular}{@{}llccccc@{}}
		\toprule
		\multirow{2}{*}{\textbf{Method}} & \multirow{2}{*}{\textbf{Backbone / protocol}} & \multicolumn{4}{c}{\textbf{OVO-Bench} $\uparrow$} & \multirow{2}{*}{\textbf{Stream-RT} $\uparrow$} \\
		\cmidrule(lr){3-6}
		& & \textbf{BW} & \textbf{RT} & \textbf{FW-Acc} & \textbf{All} & \\
		\midrule
		\rowcolor{groupgray}\multicolumn{7}{c}{\textbf{Reported online and base MLLMs}} \\
		Flash-VStream \cite{zhang2024flashvstream} & trained 7B, 1 fps & 25.35 & 29.86 & \second{44.23} & 33.15 & 23.23 \\
		Dispider \cite{qian2025dispider} & trained 7B, 1 fps & \second{36.06} & \second{54.55} & 34.72 & \second{41.78} & \second{67.63} \\
		Qwen2-VL-7B \cite{wang2024qwen2vl} & reported base model & \best{49.13} & \best{60.65} & \best{48.86} & \best{52.19} & \best{69.00} \\
		\midrule
		\rowcolor{groupgray}\multicolumn{7}{c}{\textbf{Reported training-free streaming memory/compression}} \\
		FreshMem \cite{li2026freshmem} & Qwen2-VL-7B, reported & \best{54.04} & 66.67 & 48.25 & \second{54.53} & 74.20 \\
		InfiniPot-V \cite{kim2025infinipot} & Qwen2-VL-7B, 6K & 49.91 & 60.94 & 49.18 & 53.34 & 72.75 \\
		CoRDS \cite{mahdizadeh2026cords} & Qwen2-VL-7B, 6K & 50.46 & 61.55 & \second{49.26} & 53.76 & 73.43 \\
		HERMES \cite{zhang2026hermes} & Qwen2.5-VL-7B, 6K & 48.10 & \second{68.42} & -- & -- & \second{78.72} \\
		\rowcolor{rowgray}\textbf{REVIVE (ours)} & Qwen2.5-VL-7B, 6K & \second{52.82} & \best{69.61} & \best{51.73} & \best{58.05} & \best{80.46} \\
		\midrule
		\rowcolor{groupgray}\multicolumn{7}{c}{\textbf{Training-free methods on Qwen3-VL-4B}} \\
		Qwen3-VL-4B & base model, 2 fps & 50.05 & 70.67 & -- & -- & 78.32 \\
		\rowcolor{rowgray}$+$ HERMES \cite{zhang2026hermes} & 6K tokens, 2 fps & 54.00 & 71.90 & -- & -- & \second{78.40} \\
		\rowcolor{rowgray}$+$ HERMES \cite{zhang2026hermes} & 4K tokens, 2 fps & \best{55.03} & \second{72.32} & -- & -- & 78.24 \\
		\rowcolor{rowgray}$+$ \textbf{REVIVE (ours)} & 6K tokens, 2 fps & \second{54.95} & \best{73.09} & \best{52.45} & \best{60.20} & \best{79.31} \\
		\bottomrule
	\end{tabular}
	\endgroup
	\caption{Available OVO-Bench tracks and StreamingBench accuracy. Published values follow FreshMem \cite{li2026freshmem}, CoRDS \cite{mahdizadeh2026cords}, and HERMES \cite{zhang2026hermes}; dashes are unreported, never inferred. REVIVE rows are our 6K runs; bold/underline mark the best/second-best value within each group.}
	\label{tab:main}
\end{table*}
Primary ablations use frozen LLaVA-OneVision-7B \cite{li2024llavaonevision}, while Qwen2.5-VL-7B \cite{bai2025qwen25vl} and Qwen3-VL-4B \cite{zhang2026hermes} test transfer; frames are sampled causally at the rates in Table~\ref{tab:published}, answers are decoded greedily, and the main setting uses 6,144 visible tokens with rank \(K=256\). All experiments ran on Ubuntu 20.04.3 LTS (Linux 5.15) with an Intel Xeon Silver 4210R CPU and three NVIDIA RTX 3090 GPUs (24 GB each), using NVIDIA driver 525.105.17, Python 3.9.25, and PyTorch 1.13.1+cu117. All configurations are evaluated over three complete runs with seeds 41, 42, and 43, and we report the mean performance.
The development subset is strictly disjoint from both test sets at the video and question levels.
Accept counts feasible proposals clearing \(\tau_{\mathrm{rev}}\), Success uses paired reject replay, Evid. and Index measure retained clue recall and correct event assignment, and P95 measures synchronized controller-only update latency after warm-up, excluding video decoding, vision encoding, language generation, and artifact I/O; complete thresholds, seeds, oracle construction, and timing definitions are provided in the Supplementary Material.
\subsection{Backbone-Controlled Results}

REVIVE leads all three backbone groups in Stream-RT and OVO RT/BW mean (Table~\ref{tab:published}). Relative to HERMES-6K, gains range from 1.16\% to 3.32\% in Stream-RT and from 1.70\% to 5.08\% in OVO RT/BW mean. HERMES-4K retains two narrow leads: 0.08 BW points on Qwen3-VL and 0.07 RT points on LLaVA-OneVision. Table~\ref{tab:main} shows Qwen2.5-VL gains of 4.72 BW, 1.19 RT, and 1.74 Stream-RT points over HERMES-6K, and the best RT and Stream-RT on Qwen3-VL. Cross-protocol rows provide context.

\begin{figure*}[t]
	\centering
	\includegraphics[width=0.95\linewidth]{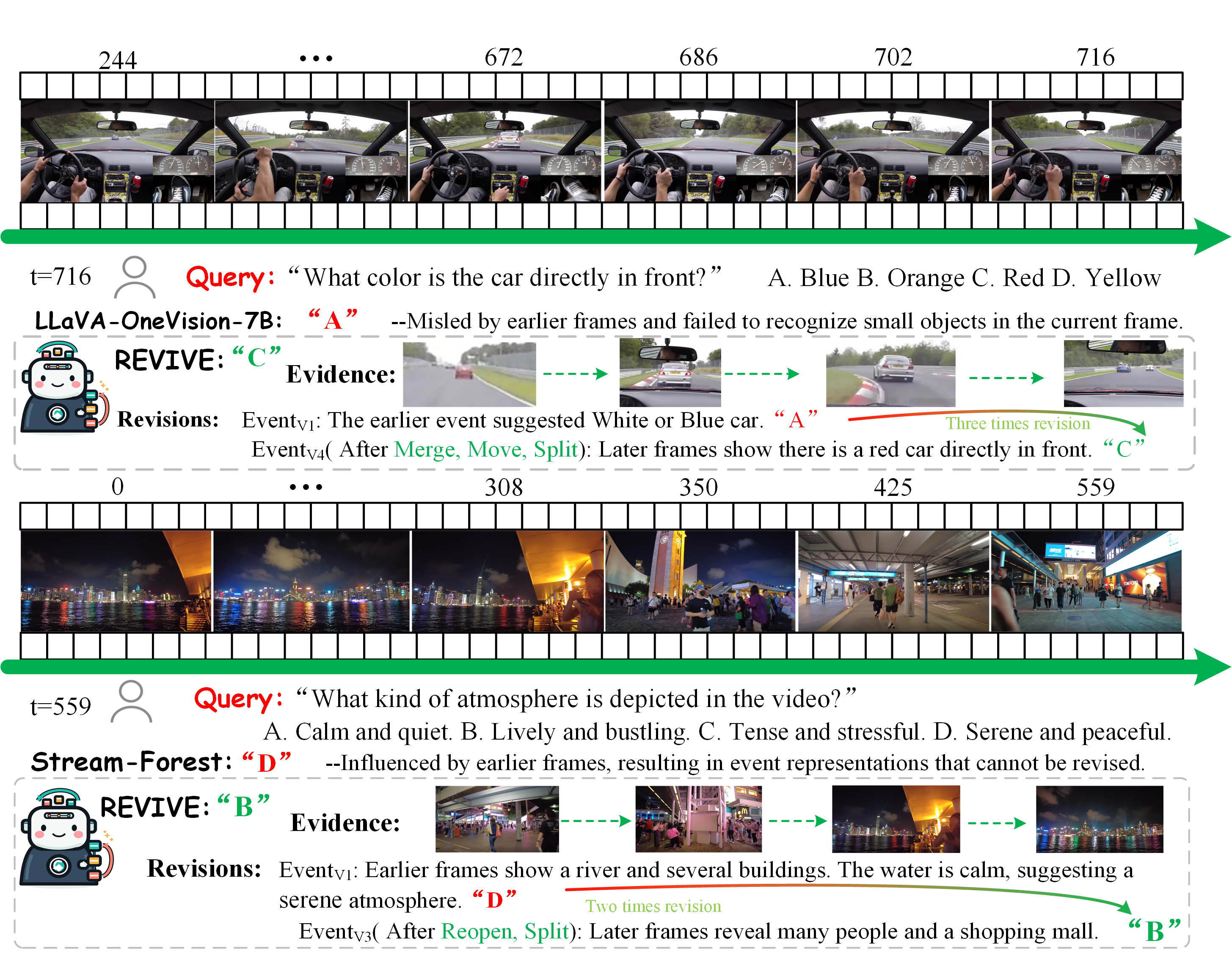}
	\caption{Examples of causal memory revision. Top: later evidence and three local revisions identify the red car ahead. Bottom: reopen and split operations incorporate later crowd and shopping-mall evidence to recognize a lively atmosphere.}
	\label{fig:cases}
\end{figure*}

\subsection{Ablations and Mechanism Diagnostics}
We next test whether the gain comes from revisability itself, from a particular operation, or merely from retaining more useful tokens.
All rows in Tables~\ref{tab:components} and~\ref{tab:interventions} use the same primary capacity unless the intervention definition requires otherwise.
\begin{table}[!t]
	\centering
	\begingroup
	\small
	\setlength{\tabcolsep}{0.3pt}
	\begin{tabular}{@{}lccccc@{}}
		\toprule
		\multirow{2}{*}{\textbf{Variant}}
		& \multicolumn{2}{c}{\textbf{Accuracy} $\uparrow$}
		& \multicolumn{2}{c}{\textbf{Revision}}
		& \multicolumn{1}{c}{\textbf{Latency} $\downarrow$} \\
		\cmidrule(lr){2-3}
		\cmidrule(lr){4-5}
		\cmidrule(l){6-6}
		& \textbf{BW$\uparrow$}
		& \shortstack{\textbf{RT}$\uparrow$}
		& \shortstack{\(\mathbf{ResRR}_{h}\)\textbf{(pp)}\(\downarrow\)}
		& \shortstack{\textbf{Close(\%)}\(\uparrow\)}
		& \textbf{P95 (ms)} \\
		\midrule
		
		\rowcolor{groupgray}
		\multicolumn{6}{c}{\textit{Memory structure}} \\
		
		w/o revision
		& 48.72 & 73.57 & 18.00 & 0.00 & \best{218} \\
		
		\begin{tabular}[c]{@{}l@{}}
			Global-basis\\
			replacement
		\end{tabular}
		& 47.95 & 72.84 & 15.00 & 16.67 & 435 \\
		
		w/o \pel
		& 49.19 & 72.69 & 14.00 & 22.22 & 328 \\
		
		\midrule
		\rowcolor{groupgray}
		\multicolumn{6}{c}{\textit{Evidence and allocation}} \\
		
		w/o \bwb
		& 49.59 & 74.06 & 12.00 & 33.33 & \second{236} \\
		
		Random witnesses
		& 49.89
		& 74.13
		& 12.33
		& 31.48
		& 302 \\
		
		Uniform budget
		& \second{50.44}
		& \second{74.48}
		& \second{11.00}
		& \second{38.89}
		& 279 \\
		
		\midrule
		\rowcolor{rowgray}
		\textbf{Full REVIVE}
		& \best{51.34}
		& \best{75.04}
		& \best{7.00}
		& \best{61.11}
		& 294 \\
		
		\bottomrule
	\end{tabular}
	\endgroup
	\caption{Component ablations at \(h=4\) s. \(\mathrm{ResRR}_{h}\) is in percentage points, Close in percent, and P95 in milliseconds.}
	\label{tab:components}
\end{table}

\noindent\textbf{Component attribution.}
Against capacity-matched no revision, full REVIVE gains 2.62 BW points, cuts residual regret from 18.00 to 7.00 percentage points, and reaches 61.11\% closure (Table~\ref{tab:components}).
Uniform allocation remains 0.90 BW points lower, while full P95 rises from 218 to 294 ms.
Global-basis replacement is least accurate and slowest, and removing the ledger reaches only 22.22\% closure.
These controls isolate revision, evidence selection, and allocation; operation-level results are reported in the Supplementary Material.

\begin{table}[!t]
\centering
\begingroup
\small
\setlength{\tabcolsep}{2.0pt}
\begin{tabular}{@{}lcccc@{}}
\toprule
\textbf{Intervention} & \textbf{BW} $\uparrow$ & \textbf{Evid.} $\uparrow$ & \textbf{Index} $\uparrow$ & \textbf{Close} $\uparrow$ \\
\midrule
\rowcolor{groupgray}\multicolumn{5}{c}{\textit{Decision controls}} \\
No revision & 48.72 & 96.29 & 58.64 & 0.00 \\
\shortstack[l]{Permuted\\\(\Delta J\)} & \shortstack{49.14\\$\pm$0.54} & \shortstack{95.14\\$\pm$0.78} & \shortstack{52.84\\$\pm$2.35} & \shortstack{37.04\\$\pm$2.62} \\
Oracle event target & \best{51.34} & \best{98.91} & \best{87.29} & \best{94.44} \\
\midrule
\rowcolor{groupgray}\multicolumn{5}{c}{\textit{Evidence and state interventions}} \\
Witness deletion & \second{49.68} & 83.09 & \second{75.84} & \second{50.00} \\
Witness mis-indexing & 49.37 & \second{97.48} & 37.06 & 22.22 \\
Frozen commit & 48.65 & 95.84 & 55.69 & 0.00 \\
\bottomrule
\end{tabular}
\endgroup
\caption{Mechanism interventions; Evid. and Index are clue retention and correct event assignment (\%).}
\label{tab:interventions}
\end{table}

\begin{table}[t]
	\centering
	\begingroup
	\small
	\setlength{\tabcolsep}{2.5pt}
	\begin{tabular}{@{}lccccc@{}}
		\toprule
		\multirow{2}{*}{\textbf{Budget} \(\boldsymbol{B}\)} & \multirow{2}{*}{\textbf{Rank} \(\boldsymbol{K}\)} & \multicolumn{2}{c}{\textbf{Accuracy} $\uparrow$} & \multicolumn{2}{c}{\textbf{Efficiency} $\downarrow$} \\
		\cmidrule(lr){3-4}\cmidrule(l){5-6}
		& & \textbf{OVO-BW} & \textbf{Stream-RT} & \textbf{Peak GB} & \textbf{P95 ms} \\
		\midrule
		\rowcolor{groupgray}\multicolumn{6}{c}{\textit{LLaVA-OneVision-7B}} \\
		4K & 256 & \second{50.18} & \second{74.29} & \best{9.98} & \best{254} \\
		6K & 256 & \best{51.34} & \best{75.04} & \second{11.07} & \second{294} \\
		\midrule
		\rowcolor{groupgray}\multicolumn{6}{c}{\textit{Qwen2.5-VL-7B}} \\
		4K & 256 & \second{51.48} & \second{79.27} & \best{11.18} & \best{257} \\
		6K & 256 & \best{52.82} & \best{80.46} & \second{12.34} & \second{296} \\
		\bottomrule
	\end{tabular}
	\endgroup
	\caption{Budget/backbone transfer; Peak GB and P95 are maxima over both benchmark runs.}
	\label{tab:crossbackbone}
\end{table}
\noindent\textbf{Evidence versus organization.}
Table~\ref{tab:interventions} separates retention from indexing: witness deletion yields 83.09\% Evid. and 49.68 BW, whereas mis-indexing retains 97.48\% of the evidence but only 37.06\% Index and 22.22\% closure.
Permuted \(\Delta J\) yields $52.84\pm2.35$ Index versus oracle targeting's 87.29\% Index and 94.44\% closure.

\noindent\textbf{Qualitative revision traces.}
Figure~\ref{fig:cases} links the aggregate evidence to two audited histories.
In the driving stream, merge, move, and split correct early color bias once the vehicle relation is visible; in the river-to-mall stream, reopen links non-contiguous evidence while split preserves the later crowd scene.
Both answers change through revised evidence organization rather than future frames.
\begin{figure}[t]
	\centering
	\includegraphics[width=\linewidth]{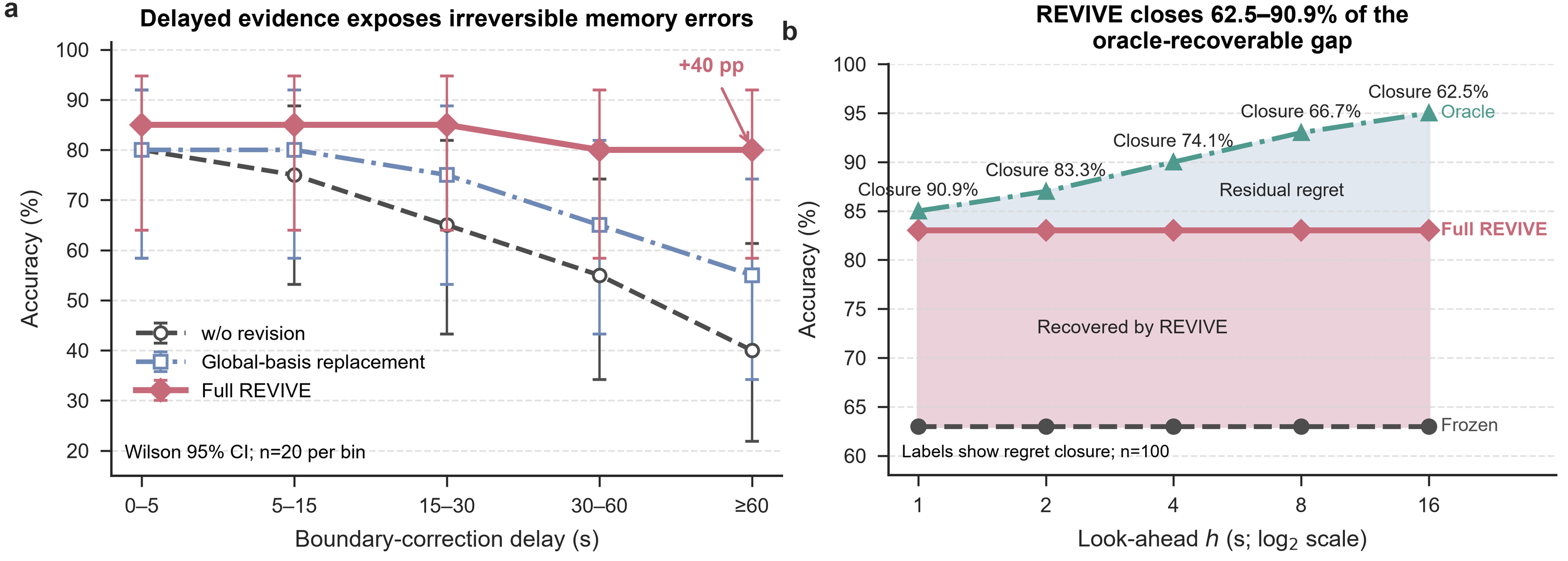}
	\caption{Diagnostics on 100 delayed-evidence samples. (a) Accuracy by delay bin (\(n=20\); Wilson 95\% CIs). (b) Accuracy and regret closure by oracle horizon. All inputs end at the query timestamp.}
	\label{fig:statistics}
\end{figure}
\subsection{Budget, Backbone Transfer, and Cost}
Moving from 4K to 6K improves LLaVA-OneVision by 1.16 BW and 0.75 Stream-RT points at an additional cost of 1.09 GB and 40 ms (Table~\ref{tab:crossbackbone}). Qwen2.5-VL gains 1.34 BW and 1.19 Stream-RT points for 1.16 GB and 39 ms. Both accuracy measures improve with budget. REVIVE uses the same controller across both frozen backbones without backbone-specific training. The 6K setting gives stronger accuracy, while 4K remains a lower-cost alternative. Supplementary Tables~S2--S6 report scaling, aligned comparisons, long-prefix accuracy, sensitivity, and query latency.

\subsection{Delay and Revision-Regret Diagnostics}

Figure~\ref{fig:statistics}a shows that, from the 0--5 s to the \(\geq60\) s bin, no-revision accuracy falls from 80\% to 40\% and global-basis replacement from 80\% to 55\%, whereas REVIVE remains stable from 85\% to 80\%.
Overlapping Wilson intervals warrant caution about per-bin significance.

In Figure~\ref{fig:statistics}b, frozen-commit and REVIVE accuracies remain at 63\% and 83\%, while the oracle rises from 85\% to 95\%; closure therefore decreases from 90.91\% to 62.50\% as \(h\) increases because the recoverable-regret denominator grows.
The horizon sweep uses frozen commit as its reference. Table~\ref{tab:components} uses capacity-matched no revision. The Supplementary Material details diagnostic construction and replay.

\section{Conclusion}
In this work, we propose REVIVE, a training-free, fixed-budget controller that addresses Premature Memory Commitment through bounded causal revision of misorganized streaming evidence. REVIVE leads all backbone-matched groups on StreamingBench and the OVO RT/BW mean; on LLaVA-OneVision, it gains 2.62 BW points and closes 61.11\% of the recoverable gap. Diagnostics attribute these gains to correcting event assignments rather than increasing memory capacity, establishing revisability as complementary to token selection. Future work should address open-ended responses, longer streams, and automatic calibration of~event~boundaries.

\section*{Acknowledgments}
This work was supported in part by the National Natural Science Foundation of China under Grant 62676280 and 62406226, in part sponsored by Shanghai Sailing Program under Grant 24YF2748700, in part by New-Generation Information Technology under the Shanghai Key Technology R\&D Program under Grant 25511103500.

{
\bibliography{wdz}
}

\end{document}